\documentclass[letterpaper]{article} 
\usepackage[preprint]{aaai2027}
\usepackage[hyphens]{url}  
\usepackage{graphicx} 
\usepackage{natbib}  
\usepackage{caption} 
\usepackage[utf8]{inputenc}
\usepackage{booktabs}
\usepackage{amsfonts}
\usepackage{nicefrac}
\usepackage{microtype}
\usepackage{xcolor}
\usepackage{multirow}
\usepackage{subcaption}
\usepackage{enumitem}
\usepackage{algorithm}
\usepackage{algorithmic}
\usepackage{pgfplots}
\usepackage{pgfplotstable}
\pgfplotsset{compat=1.18}

\newtheorem{definition}{Definition}

\newcommand{\archname}[0]{\textsc{TrajRoformer}}

\usepackage{amsmath,amsfonts,bm}

\def\Figref#1{Figure~\ref{#1}}

\def\Secref#1{Section~\ref{#1}}

\def\eqref#1{equation~\ref{#1}}

\def\1{\bm{1}}

\def\vb{{\bm{b}}}
\def\vc{{\bm{c}}}

\def\vh{{\bm{h}}}

\def\vk{{\bm{k}}}

\def\vm{{\bm{m}}}

\def\vq{{\bm{q}}}

\def\vt{{\bm{t}}}

\def\vx{{\bm{x}}}

\def\mK{{\bm{K}}}

\def\mQ{{\bm{Q}}}

\def\mV{{\bm{V}}}
\def\mW{{\bm{W}}}
\def\mX{{\bm{X}}}

\DeclareMathAlphabet{\mathsfit}{\encodingdefault}{\sfdefault}{m}{sl}
\SetMathAlphabet{\mathsfit}{bold}{\encodingdefault}{\sfdefault}{bx}{n}

\def\gE{{\mathcal{E}}}

\def\gG{{\mathcal{G}}}

\def\gT{{\mathcal{T}}}

\def\gV{{\mathcal{V}}}

\def\sT{{\mathbb{T}}}

\newcommand{\Ls}{\mathcal{L}}
\newcommand{\R}{\mathbb{R}}

\definecolor{gruvblue}{HTML}{076678}
\definecolor{gruvred}{RGB}{204,36,29}
\definecolor{gruvorange}{HTML}{af3a03}
\definecolor{gruvaqua}{HTML}{427b58}
\newcommand{\first}[1]{\textcolor{gruvorange}{\textbf{#1}}}
\newcommand{\second}[1]{\textcolor{gruvblue}{\underline{#1}}}
\newcommand{\std}[1]{{\scriptsize$\pm$#1}}
\pgfplotsset{
  hp yaxis/.style={ymin=80, ymax=340, ytick={100,150,200,250,300}},
  hp size/.style={width=6cm, height=4.5cm},
  hp ytick width/.style={yticklabel style={text width=1.2em, align=right}},
  hp no sci/.style={scaled ticks=false, /pgf/number format/fixed},
  hp xpad/.style={enlarge x limits=0.0},
  hp axis/.style={
    hp size, hp ytick width, hp yaxis, hp no sci, hp xpad,
    xtick=data, grid=major, grid style={gray!30},
  },
  hp legend/.style={
    legend style={at={(0.02,0.98)}, anchor=north west, font=\scriptsize,
      draw=gray!50, fill=white, fill opacity=0.8, text opacity=1,
      cells={anchor=west}},
    legend entries={$\Delta t_a{=}4$\,min, $\Delta t_a{=}2$\,min, $\Delta t_a{=}1$\,min},
  },
  hp curve 4/.style={gruvred, very thick, mark=*, mark size=1.2pt},
  hp curve 2/.style={gruvblue, very thick, mark=square*, mark size=1.2pt},
  hp curve 1/.style={gruvaqua, very thick, mark=triangle*, mark size=2.4pt},
}
\newcommand{\hpcurves}{%
  \addplot[hp curve 4] table[x expr=\coordindex, y=y4] {\datatable};
  \addplot[hp curve 2] table[x expr=\coordindex, y=y2] {\datatable};
  \addplot[hp curve 1] table[x expr=\coordindex, y=y1] {\datatable};
}
\newcommand{\hpdashed}[1]{%
  \draw[dashed, gray, thin] (axis cs:#1, \pgfkeysvalueof{/pgfplots/ymin})
    -- (axis cs:#1, \pgfkeysvalueof{/pgfplots/ymax});
}

\title{\archname: Learning-based Sparse Trajectory Recovery without Dense Training Data}

\author{
    Yan Lin\textsuperscript{\rm 1},
    Liwei Deng\textsuperscript{\rm 1},
    Jilin Hu\textsuperscript{\rm 2},
    Christian S. Jensen\textsuperscript{\rm 1},
    Shengnan Guo\textsuperscript{\rm 3},
    Huaiyu Wan\textsuperscript{\rm 3}
}
\affiliations{
    \textsuperscript{\rm 1}Department of Computer Science, Aalborg University, Denmark\\
    \textsuperscript{\rm 2}School of Data Science and Engineering, East China Normal University, China\\
    \textsuperscript{\rm 3}School of Computer Science and Technology, Beijing Jiaotong University, China
}

\begin{document}

\maketitle

\begin{abstract}
Vehicle GPS trajectories are the data foundation for many tasks in intelligent transportation.
Yet, available trajectories are commonly sparse, with long sampling intervals that fail to preserve fine-grained movement and degrade the performance of downstream tasks.
Trajectory recovery addresses this by recovering dense trajectories with short sampling intervals from sparse counterparts.
Recent learning-based recovery methods are more accurate than traditional rule-based ones but rely on large-scale dense trajectory datasets for training, as they cannot generalize to shorter target intervals than those in their training trajectories.
This is a problem as available trajectories are often capped at sparse sampling intervals.
We propose \archname, a new learning-based trajectory recovery method that generalizes to target sampling intervals shorter than those in its training trajectories, through three innovations.
First, encoding the relative temporal and spatial features between trajectory points as angular differences, turning recovery to a shorter interval into an interpolation within the range of relative features seen during training.
Second, learning the dataset's collective movement explicitly by having the model teach itself from a denser to a sparser sampling, enabling recovery to a shorter interval to follow that movement.
Third, filling the missing points from sparse to dense in halving steps, each a small upsampling within the range seen during training.
We report on comprehensive experiments on two real-world trajectory datasets, showing that \archname{} achieves its design goal.
\end{abstract}

\section{Introduction}
A vehicle GPS trajectory is a sequence of timestamped locations that captures the movement of a vehicle during a trip. It is formulated as $\gT=\langle (c_1, t_1), (c_2, t_2), \dots, (c_n, t_n)\rangle$, where $(c_i,t_i)$ is the $i$-th trajectory point, $c_i$ is a 2D coordinate pair, and $t_i$ is a timestamp. Trajectories serve as the data foundation for important tasks in intelligent transportation, including trajectory prediction~\citep{yan2023precln, zhang2023deeptrip}, anomaly detection~\citep{liu2020online, zhang2023online}, travel time estimation~\citep{wang2023multi, lin2023origin}, and traffic forecasting~\citep{guo2019attention, jiang2023pdformer}.
In practice, due to factors including the chosen recording frequencies of GPS devices, data transmission costs and data storage limitations, trajectories are often sparse. In a sparse trajectory, the sampling interval $\Delta t=t_i - t_{i-1}$ is relatively long, for example no less than 1 minute. Such sparse trajectories fail to preserve the fine-grained movement information of vehicles, thus adversely affecting the tasks that use them.
To address this, \textit{trajectory recovery} aims to recover fine-grained movement information, i.e., dense trajectories, from sparse trajectories. For example, trajectory recovery may aim to recover 15-second trajectories from ones with sampling intervals exceeding 1 minute.

Several learning-based recovery methods have been proposed, which have been shown to be more accurate than traditional rule-based methods. The learning-based methods rely on available trajectories to train models that then take sparse trajectories as input and output corresponding dense trajectories~\citep{chen2023rntrajrec, wei2024micro, wei2025plmtrajrec}.
A key limitation of these methods is that they rely on dense trajectories for training, to construct training data pairs of input and output trajectories. In practice, the effect is that output sampling intervals cannot go below the sampling intervals in the trajectories available for training.
When existing learning-based methods are trained using data pairs constructed based on available sparse trajectories, their performance degrades when having to output dense trajectories with short sampling intervals (\Secref{sec:performance-comparison}).

\begin{figure}[t]
  \centering
  \begin{subfigure}[b]{0.32\columnwidth}
    \centering
    \pgfplotstableread{comp/dist/lng.dat}\datatablelng
\resizebox{\textwidth}{!}{%
\begin{tikzpicture}
\begin{axis}[
  width=6cm, height=4cm,
  grid=major,
  grid style={gray!30},
  scaled ticks=false,
  /pgf/number format/fixed,
  xtick={-8.65, -8.63, -8.61, -8.59},
  xticklabel style={/pgf/number format/precision=2},
  yticklabels={},
  enlarge x limits=0.0,
]
\addplot[gruvblue, thick, fill=gruvblue, fill opacity=0.25]
  table[x=x, y=dense] {\datatablelng} \closedcycle;
\addplot[gruvred, thick, fill=gruvred, fill opacity=0.25]
  table[x=x, y=sparse] {\datatablelng} \closedcycle;
\end{axis}
\end{tikzpicture}%
}
    \vspace{-10pt}
    \caption{Longitude}
    \label{fig:dist-lng}
  \end{subfigure}
  \hfill
  \begin{subfigure}[b]{0.32\columnwidth}
    \centering
    \pgfplotstableread{comp/dist/lat.dat}\datatablelat
\resizebox{\textwidth}{!}{%
\begin{tikzpicture}
\begin{axis}[
  width=6cm, height=4cm,
  grid=major,
  grid style={gray!30},
  scaled ticks=false,
  /pgf/number format/fixed,
  xtick={41.15, 41.16, 41.17},
  xticklabel style={/pgf/number format/precision=2},
  yticklabels={},
  enlarge x limits=0.0,
]
\addplot[gruvblue, thick, fill=gruvblue, fill opacity=0.25]
  table[x=x, y=dense] {\datatablelat} \closedcycle;
\addplot[gruvred, thick, fill=gruvred, fill opacity=0.25]
  table[x=x, y=sparse] {\datatablelat} \closedcycle;
\end{axis}
\end{tikzpicture}%
}
    \vspace{-10pt}
    \caption{Latitude}
    \label{fig:dist-lat}
  \end{subfigure}
  \hfill
  \begin{subfigure}[b]{0.32\columnwidth}
    \centering
    \pgfplotstableread{comp/dist/spatial_distance.dat}\datatablesdist
\resizebox{\textwidth}{!}{%
\begin{tikzpicture}
\begin{axis}[
  width=6cm, height=4cm,
  grid=major,
  grid style={gray!30},
  scaled ticks=false,
  /pgf/number format/fixed,
  xmin=0.0,
  xmax=1.5,
  ymax=7,
  xtick={0, 0.4, 0.8, 1.2},
  yticklabels={},
  legend style={at={(0.97,0.97)}, anchor=north east,
    draw=gray!50, fill=white, fill opacity=0.8, text opacity=1},
  enlarge x limits=0.05,
]
\addplot[gruvblue, thick, fill=gruvblue, fill opacity=0.25]
  table[x=x, y=dense] {\datatablesdist} \closedcycle;
\addplot[gruvred, thick, fill=gruvred, fill opacity=0.25]
  table[x=x, y=sparse] {\datatablesdist} \closedcycle;
\legend{15\,sec, 1\,min}
\end{axis}
\end{tikzpicture}%
}
    \vspace{-10pt}
    \caption{Distance (km)}
    \label{fig:dist-spatial-distance}
  \end{subfigure}
  \caption{Distributions of absolute (a--b) and relative (c) spatial features in dense (15-second sampling interval) and sparse (1-minute sampling interval) trajectories sourced from the Porto dataset~\citep{moreira2013predicting}.}
  \label{fig:motivation}
\end{figure}
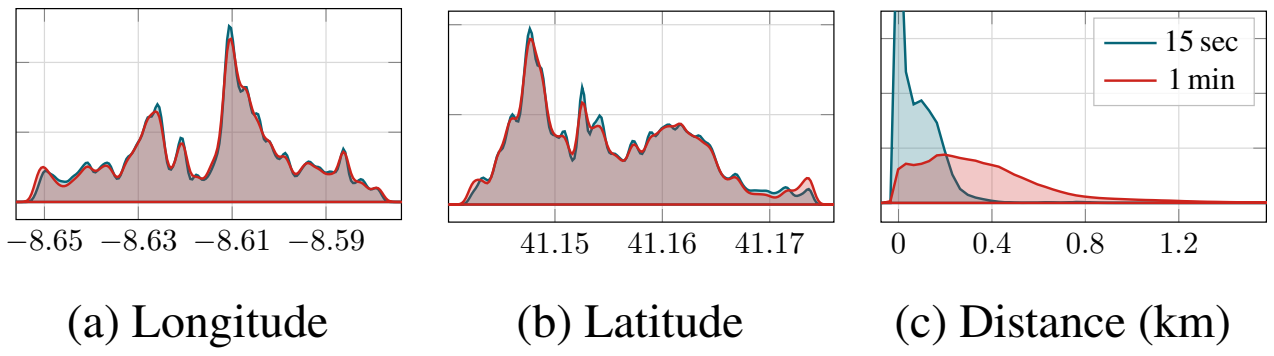

In this study, we aim to tackle this limitation.
We formulate the task of trajectory recovery without dense training trajectories, where a model trained only on the available sparse trajectories must generalize to output trajectories denser than those available during training.
We identify the major challenge of this task, namely the shift in distribution of relative features between trajectory points.
Absolute features barely shift between sparse and dense trajectories sourced from the same dataset, as Figures~\ref{fig:dist-lng} and \ref{fig:dist-lat} show for absolute spatial features; and the same holds for absolute temporal features.
Relative features do shift, as Figure~\ref{fig:dist-spatial-distance} shows for the spatial distance between consecutive trajectory points, and relative temporal features like the sampling interval shift in the same way.
Generalizing across this shift in relative features is therefore the central difficulty when having to recover trajectories with shorter intervals than those present in training trajectories.
We find that handling this well requires care in how relative features are represented in a model, in how dense trajectories are recovered from their sparse counterparts, and in how a model is trained when shorter target intervals have no labels of their own.

Specifically, we propose \textit{\underline{Traj}ectory \underline{Ro}tary Trans\underline{former}} (\textbf{\archname}), a new learning-based trajectory recovery method that generalizes to target sampling intervals shorter than those in its training trajectories.
The contributions are as follows.
\begin{itemize}[leftmargin=*]
\item We propose \archname, a learning-based method that requires only sparse trajectories for training, not relying on dense trajectories or paired data at different sampling intervals, yet generalizes to target sampling intervals shorter than those seen during training.
\item To achieve this, \archname{} introduces three innovations.
First, a \textit{trajectory rotary encoding} layer that encodes the relative temporal and spatial features between trajectory points as angular differences in the attention, turning recovery to a shorter interval into interpolation within the range of relative features seen during training.
Second, a \textit{cross-rate self-distillation} objective that lets the model learn the dataset's collective movement explicitly, with a teacher recovering from a denser sampling teaching a student to recover from a sparser one.
Third, a \textit{bisection recovery} procedure that fills the missing points from sparse to dense in halving steps, each a small upsampling within the range seen during training.
\item We report on extensive experiments on two real-world trajectory datasets, showing that, when recovering to intervals shorter than those seen during training, \archname{} reduces coordinate recovery error by 15\%--37\% and improves road segment accuracy by 9\%--15\% over the strongest existing method.
\end{itemize}

\section{Related Work}
\label{sec:related}
Trajectory recovery has been studied extensively~\citep{wang2021survey, chen2024deep}. Traditional methods rely on predefined rules to model vehicle movement, such as assuming uniform linear motion for linear interpolation~\citep{hoteit2014estimating}, following the most popular route~\citep{chen2011discovering, chen2016learning, su2013calibrating}, or using Markov models to capture transitions between consecutive points~\citep{banerjee2014inferring, zheng2012reducing}. These methods are limited by simple assumptions or low-order transitions, resulting in low recovery accuracy.

Recent deep learning-based methods achieve substantially higher accuracy. Free-space methods recover GPS coordinates from sparse trajectories directly, using architectures such as RNN-based seq2seq~\citep{wang2019deep}, attention with LSTM~\citep{xia2021attnmove}, graph neural networks~\citep{sun2021periodicmove}, and Transformers~\citep{chen2023teri, si2023trajbert}. Map-matched methods further exploit road network structure so that the recovered trajectory points are located on road segments~\citep{ren2021mtrajrec, chen2023rntrajrec, wei2024micro, liu2024lighttr, wei2025plmtrajrec, sun2025tedtrajrec}. In practice, free-space recovery followed by a separate map-matching step can achieve comparable results, while map-matched methods can be more computationally efficient.

While achieving the best performance, learning-based methods depend on the availability of large-scale dense trajectory datasets for training. Map-matched methods further require ground-truth map-matched trajectories, which themselves depend on running map-matching on dense trajectories because map-matching on sparse trajectories yields inaccurate assignments of points to road segments.
When only sparse trajectories are available, it is instead attractive to first recover dense free-space trajectories and then apply map-matching in a post-processing step to obtain more accurate road network-related features.
More importantly, no existing methods address generalization to target sampling intervals shorter than those in the training trajectories, which is the focus of this study.

\section{Preliminaries}
\begin{definition}[Vehicle GPS Trajectory]
A vehicle GPS trajectory is a time-ordered sequence of timestamped 2D coordinates, denoted $\gT=\langle (c_1, t_1), (c_2, t_2), \dots, (c_n, t_n)\rangle$, where $c_i = (x_i, y_i) \in \R^2$ are the coordinates of the vehicle at time $t_i$ and $n$ is the length of the trajectory.
The sampling interval of $\gT$ is defined as $\Delta t=t_i - t_{i-1}$, $2 \leq i \leq n$.
\end{definition}

\begin{definition}[Road Network]
A road network is modeled as a directed spatial graph $\gG = (\gV, \gE, l)$, where $\gV$ is the set of nodes and $\gE$ is the set of edges. Each node $v \in \gV$ represents an intersection or an end of a road. Each edge $e = (v_i, v_j) \in \gE$ represents a road segment defined by its start node $e.\mathrm{start} = v_i \in \gV$ and end node $e.\mathrm{end} = v_j \in \gV$.
Finally, $l: \gV \rightarrow \R^2$ maps each node to its geographic location.
\end{definition}

\begin{definition}[Trajectory Dataset]
\label{def:traj-dataset}
A trajectory dataset $\sT = \{\gT^{(1)}, \gT^{(2)}, \dots, \gT^{(N)}\}$ is a collection of $N$ vehicle GPS trajectories.
The available sampling interval $\Delta t_a$ of $\sT$ is the shortest sampling interval across all trajectories in $\sT$, i.e., no trajectory in $\sT$ has a sampling interval shorter than $\Delta t_a$.
\end{definition}

\noindent \textbf{Problem definition.}
\textit{Trajectory recovery without dense training trajectories.}
Given a trajectory dataset $\sT$ with available sampling interval $\Delta t_a$ and a sparse trajectory with sampling interval $\Delta t_s \geq \Delta t_a$, the goal is to recover the sparse trajectory into its dense counterpart with a target sampling interval $\Delta t_d < \Delta t_a$, using a model trained only on $\sT$.

\begin{figure*}[!t]
  \centering
  \includegraphics[width=\textwidth]{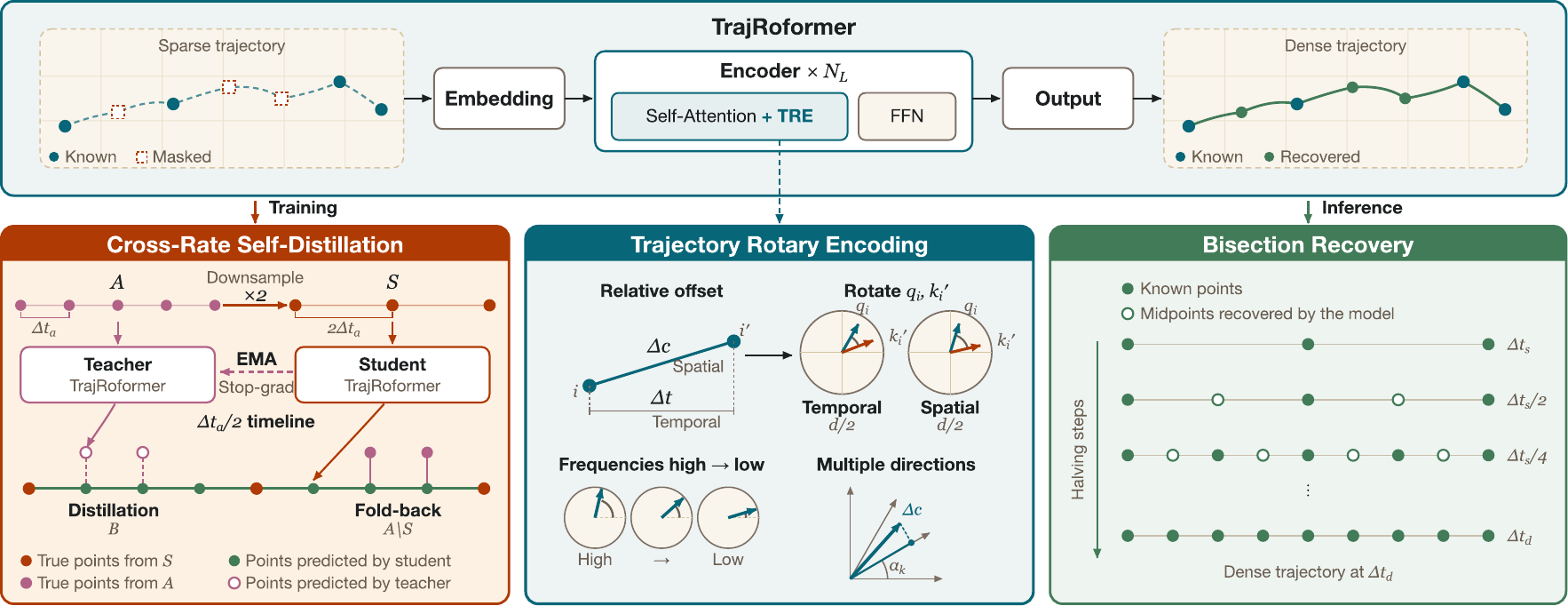}
  \caption{Overview of \archname{}. It is an encoder-only Transformer built on trajectory rotary encoding, trained by cross-rate self-distillation, and turning a sparse trajectory into a dense one through bisection recovery at inference.}
  \label{fig:framework}
\end{figure*}

\section{\archname{} Method}
\label{sec:method}

We describe \archname{} (\Figref{fig:framework}), starting with the \textit{trajectory rotary encoding} layer (\Secref{sec:tre}), which encodes relative features between trajectory points directly into a self-attention mechanism.
We build \archname{} as an encoder-only Transformer around this layer (\Secref{sec:arch}).
We train it with a \textit{cross-rate self-distillation} objective (\Secref{sec:train}) that makes the model learn the dataset's collective movement explicitly.
At inference, we recover the dense trajectory through a \textit{bisection recovery} procedure (\Secref{sec:infer}) that proceeds from sparse to dense.

\subsection{Trajectory Rotary Encoding}
\label{sec:tre}
As discussed in the introduction, the main challenge to generalize to sampling intervals shorter than those during training is to contend with the distributional shift in relative features between trajectory points, such as the shift in spatial distance between consecutive points shown in Figure~\ref{fig:dist-spatial-distance}.
We consider this when designing the trajectory rotary encoding layer, which makes the attention score between any two trajectory points depend on their relative temporal interval and spatial displacement.
Inspired by Rotary Position Embedding~\citep{su2024roformer}, we rotate query and key vectors within each pair of dimensions in an attention head by angles derived from the timestamp and coordinates of each trajectory point.

For each attention head with per-head dimensionality $d$, the first $d/2$ dimensions encode temporal information, and the second $d/2$ encode spatial information. Each half consists of $d/4$ pairs of dimensions. For each pair $(2j, 2j{+}1)$ with rotation angle $\phi_{i,j}$ at trajectory point $i$, the query and key components are rotated as follows:
\begin{equation}
\begin{split}
\begin{pmatrix} \tilde{q}_{i,2j} \\ \tilde{q}_{i,2j+1} \end{pmatrix} &= \begin{pmatrix} \cos\phi_{i,j} & -\sin\phi_{i,j} \\ \sin\phi_{i,j} & \cos\phi_{i,j} \end{pmatrix} \begin{pmatrix} q_{i,2j} \\ q_{i,2j+1} \end{pmatrix} \\
\begin{pmatrix} \tilde{k}_{i,2j} \\ \tilde{k}_{i,2j+1} \end{pmatrix} &= \begin{pmatrix} \cos\phi_{i,j} & -\sin\phi_{i,j} \\ \sin\phi_{i,j} & \cos\phi_{i,j} \end{pmatrix} \begin{pmatrix} k_{i,2j} \\ k_{i,2j+1} \end{pmatrix}
\end{split}
\label{eq:rotation}
\end{equation} The attention score $\tilde{\vq}_i^\top \tilde{\vk}_{i'} / \sqrt{d}$ then sums the contributions from each pair, where each contribution depends only on the angular difference $\phi_{i,j} - \phi_{i',j}$ rather than the individual angles. Below, we define how these angles are computed from timestamps and coordinates. Each pair is assigned a frequency that converts the input feature into a rotation angle.

\paragraph{Temporal encoding.}
The $d/4$ temporal pairs have frequencies progressing from high to low:
\begin{equation}
\theta_j^{(\mathrm{t})} = \frac{2\pi}{\lambda_{\min}^{(\mathrm{t})}} \left(\frac{\lambda_{\min}^{(\mathrm{t})}}{\lambda_{\max}^{(\mathrm{t})}}\right)^{\!\frac{j}{d/4-1}} \quad j = 0, 1, \ldots, \frac{d}{4}-1,
\label{eq:temporal-freq}
\end{equation}
where $\lambda_{\min}^{(\mathrm{t})}$ and $\lambda_{\max}^{(\mathrm{t})}$ are the minimum and maximum temporal wavelengths, configured according to the time scales of the trajectory data.
The rotation angle for the $j$-th pair of dimensions $(2j, 2j{+}1)$ at trajectory point $i$ is applied via Eq.~\ref{eq:rotation} with $\phi_{i,j}^{(\mathrm{t})} = t_i \cdot \theta_j^{(\mathrm{t})}$.

\paragraph{Spatial encoding.}
The $d/4$ spatial dimension pairs are organized as $K$ directions with $F = d/(4K)$ frequencies per direction. Each dimension pair is indexed by a direction $k$ and a frequency index $j$, corresponding to dimensions $(2(kF{+}j),\; 2(kF{+}j){+}1)$ in the spatial half. The $K$ directions $\{\alpha_k\}_{k=0}^{K-1}$ are learnable parameters, initialized to evenly spaced values over a closed quarter arc with both endpoints included:
\begin{equation}
\alpha_k \leftarrow \frac{\pi k}{2(K-1)} \quad k = 0, 1, \ldots, K-1\quad K > 1
\label{eq:directions}
\end{equation}
For each direction $k$, the coordinates $c_i = (x_i, y_i)$ are projected onto that direction:
\begin{equation}
p_{i,k} = x_i \cos\alpha_k + y_i \sin\alpha_k
\label{eq:projection}
\end{equation}
The $F$ frequencies per direction also progress from high to low:
\begin{equation}
\theta_j^{(\mathrm{s})} = \frac{2\pi}{\lambda_{\min}^{(\mathrm{s})}} \left(\frac{\lambda_{\min}^{(\mathrm{s})}}{\lambda_{\max}^{(\mathrm{s})}}\right)^{\!\frac{j}{F-1}} \quad j = 0, 1, \ldots, F-1,
\label{eq:spatial-freq}
\end{equation}
where $\lambda_{\min}^{(\mathrm{s})}$ and $\lambda_{\max}^{(\mathrm{s})}$ are the minimum and maximum spatial wavelengths. The rotation angle for the dimension pair at direction $k$ and frequency $j$, at trajectory point $i$, is applied via Eq.~\ref{eq:rotation} with $\phi_{i,(k,j)}^{(\mathrm{s})} = p_{i,k} \cdot \theta_j^{(\mathrm{s})}$.
For trajectory points whose coordinates are unknown (masked points to be recovered), the spatial rotation angles are set to zero so that the rotation reduces to identity.
Projecting onto $K$ learnable directions lets the attention score capture relative spatial displacements along multiple orientations adapted to the data.

This encoding layer makes the attention score depend on exactly the relative features the introduction identified as subject to distributional shift, and decomposing each into many frequency granularities lets the encoding generalize across them.
High-frequency pairs complete many rotations within the minimum training interval $\Delta t_a$, so they have already encountered every angular difference in $[0, 2\pi)$ and distinguish shorter intervals $\Delta t_d < \Delta t_a$ natively.
Low-frequency pairs produce smaller differences at $\Delta t_d$ that still fall within their training range.
Recovering to a shorter interval therefore becomes an interpolation within each pair's training range rather than an extrapolation.

\subsection{Encoder-only Architecture}
\label{sec:arch}

Given a source trajectory and a target sampling interval, \archname{} constructs an input sequence at the target interval. 
For each position in this sequence, if the timestamp matches a source trajectory point, its coordinates are embedded via a linear projection.
If no source point matches, a learnable mask token is used instead.

The embedded sequence is processed by a stack of pre-norm Transformer~\citep{vaswani2017attention} encoder layers.
In each layer's multi-head self-attention, query and key vectors are first obtained via linear projections.
Then the trajectory rotary encoding rotations (\Secref{sec:tre}) are applied before computing scaled dot-product attention.
After the final layer, a linear projection maps each position's representation to the predicted coordinates $\hat{c}_i$.
Full details of the model are provided in Appendix~\ref{sec:arch-details}.

\subsection{Cross-Rate Self-Distillation}
\label{sec:train}

The realistic path between two sparse points is determined by how all trajectories move through the corresponding area, a collective movement that emerges across the dataset.
The available sparse trajectories cover the same area as dense ones, as the matching absolute feature distributions in Figures~\ref{fig:dist-lng} and \ref{fig:dist-lat} show, so a model trained across the dataset learns this collective movement at the available interval its labels supervise.
Cross-rate self-distillation is an explicit way for the model to learn this collective movement, by pairing a teacher with a student.
The teacher recovers a point reliably from a denser sampling of the trajectory, and its recovery follows the collective movement it has learned.
The student takes that recovery as the target for recovering the same point from a sparser sampling, learning to follow the same movement from sparse trajectories.

The teacher is thus a steadier copy of the student, maintained as an exponential moving average of its weights (Appendix~\ref{sec:app-teacher}).
For each training trajectory, the teacher conditions on the observed points $\mathcal{A}$, sampled at the available interval $\Delta t_a$, and the student conditions on $\mathcal{S} \subset \mathcal{A}$, obtained by downsampling $\mathcal{A}$ to interval $2\Delta t_a$.
The denser set $\mathcal{A}$ is privileged information available only to the teacher, and distillation transfers it to the student~\citep{vapnik2015learning,lopezpaz2016unifying}.
Both recover onto a common timeline at half the available interval, $\Delta t_a/2$, on which the observed points $\mathcal{A}$ occupy every other position and the denser positions in-between form the unlabeled set $\mathcal{B}$.

The student is trained on a fold-back term and a distillation term.
The fold-back term grounds the recovery in real observations by making the student reproduce the coordinates $c_i$ at the observed points that it does not condition on, $\mathcal{A} \setminus \mathcal{S}$:
\begin{equation}
\Ls_\mathrm{fold} = \frac{1}{|\mathcal{A} \setminus \mathcal{S}|} \sum_{i \in \mathcal{A} \setminus \mathcal{S}} \| \hat{c}_i - c_i \|^2 ,
\label{eq:fold}
\end{equation}
where $\hat{c}_i$ is the student prediction.

The distillation term supplies a signal at the denser positions $\mathcal{B}$, which have no labels, by matching the student to the teacher prediction $\tilde{c}_i$:
\begin{equation}
\Ls_\mathrm{distill} = \frac{1}{|\mathcal{B}|} \sum_{i \in \mathcal{B}} w_i \, \| \hat{c}_i - \tilde{c}_i \|^2 ,
\label{eq:distill}
\end{equation}
where the reliability weight $w_i$ down-weights the denser positions where the teacher target is not trustworthy, judged by how well the teacher recovers a held-out fraction of the observed positions in the same trajectory (Appendix~\ref{sec:app-reliability}).
This target follows the collective movement the teacher has learned, so matching it teaches the student to follow that movement at the denser positions.

The student is trained on $\Ls_\mathrm{fold} + \gamma\,\Ls_\mathrm{distill}$, and the teacher is treated as a fixed target so the two models do not collapse together (Appendix~\ref{sec:app-training}).
The distillation weight $\gamma$ balances the supervised fold-back term against the distillation term, and we set $\gamma = 0.3$ based on the sensitivity study in Figure~\ref{fig:hp-gamma}.
After training, the student is used to perform inference.

\subsection{Bisection Recovery}
\label{sec:infer}

When the ratio $\Delta t_s/\Delta t_d$ between the source and target intervals is large, filling all the missing points within each source gap in a single pass exceeds by far what the model can fill per gap during training.
We therefore recover from sparse to dense in halving steps, with each step being a small upsampling within the range the student was trained on during cross-rate self-distillation.

Starting from the source points as the known points, each step inserts a mask token at the temporal midpoint between every pair of adjacent known points, recovers the coordinates of these midpoints in a single forward pass, and treats them as known points in the next step.
The procedure stops once the spacing reaches the target interval $\Delta t_d$, taking $\lceil \log_2(\Delta t_s/\Delta t_d) \rceil$ steps.

To obtain road network-related features such as road segment indices, we optionally apply an HMM-based map-matching algorithm~\citep{newson2009hidden} to the recovered trajectory in a post-processing step, as discussed in \Secref{sec:related}.

\section{Experiments}
We evaluate the effectiveness of \archname{} at generalizing to shorter target sampling intervals than those seen during training when performing the trajectory recovery task.
We perform experiments on two real-world vehicle GPS trajectory datasets, covering \archname{} and several existing trajectory recovery methods, under varying experimental settings.

\subsection{Datasets}
We use two vehicle GPS trajectory datasets from Chengdu\footnote{https://outreach.didichuxing.com/}, China, and Porto~\citep{moreira2013predicting}\footnote{https://www.kaggle.com/competitions/pkdd-15-predict-taxi-service-trajectory-i}, Portugal.
We also use road network data for the areas covered by the trajectories from OpenStreetMap\footnote{https://www.openstreetmap.org}.
All trajectories are standardized to a 15-second sampling interval.
We remove trajectories with travel times below 5 minutes or above 1 hour.
For each city, we focus the road network on commonly used road types (Primary, Secondary, Trunk, and Tertiary for Chengdu; Primary, Secondary, Motorway, and Tertiary for Porto) and apply a map-matching algorithm~\citep{newson2009hidden} to align trajectories with the road network, discarding trajectories that cannot be matched.
The GPS coordinates of each trajectory are projected to a local Cartesian frame, then centered and scaled for model input (Appendix~\ref{sec:app-coord}).
Upon preprocessing, the Chengdu dataset contains 118,354 trajectories in a road network of 2,504 segments, covering a latitude range of (30.655, 30.727) and a longitude range of (104.043, 104.129).
The Porto dataset contains 322,079 trajectories in 2,224 road segments, covering a latitude range of (41.142, 41.174) and a longitude range of ($-$8.652, $-$8.578).

\subsection{Methods Covered}
In addition to \archname{}, we cover several existing trajectory recovery methods.
The following rule-based methods are compared.
\textbf{HMM + ShortestPath}~\citep{newson2009hidden} projects sparse trajectories onto the road network using a hidden Markov model (HMM) and fills gaps via shortest-path routing.
\textbf{Linear + HMM}~\citep{hoteit2014estimating, newson2009hidden} interpolates missing GPS coordinates linearly and then applies HMM map matching.

The following learning-based methods are compared.
\textbf{DHTR + HMM}~\citep{wang2019deep, newson2009hidden} uses a seq2seq model with Kalman filtering to recover trajectory coordinates, followed by HMM map matching.
\textbf{AttnMove + Rule}~\citep{xia2021attnmove} uses attention mechanisms to predict missing road segments and uses rule-based positioning.
\textbf{MTrajRec}~\citep{ren2021mtrajrec} adopts a GRU-based seq2seq framework with multi-task learning for map-constrained trajectory recovery.
\textbf{T3S}~\citep{yang2021t3s} uses LSTM and attention mechanisms to encode sparse trajectories.
\textbf{TERI}~\citep{chen2023teri} is a Transformer-based two-stage framework that first predicts the number of missing points and then recovers their coordinates. We use only its second stage.
\textbf{TrajBERT}~\citep{si2023trajbert} uses a Transformer encoder with bidirectional neighbor selection to learn mobility patterns from sparse trajectories.
Since T3S, TERI, and TrajBERT cannot directly generate output in the desired format, we append the decoder of MTrajRec to each, denoted as \textbf{T3S + Decoder}, \textbf{TERI + Decoder}, and \textbf{TrajBERT + Decoder}, respectively.
\textbf{RNTrajRec}~\citep{chen2023rntrajrec} uses a Transformer to capture spatiotemporal correlations while integrating road network structure.
\textbf{MM-STGED}~\citep{wei2024micro} models trajectories from a graph perspective, capturing micro and macro semantic information.
\textbf{PLMTrajRec}~\citep{wei2025plmtrajrec} adapts a pre-trained language model for trajectory recovery.
\textbf{TedTrajRec}~\citep{sun2025tedtrajrec} uses a time-aware Transformer that integrates neural ordinary differential equations into the attention mechanism to model continuous-time dynamics.

\begin{table*}[!t]
  \centering
  \setlength{\tabcolsep}{4.2pt}
  \resizebox{1.0\linewidth}{!}{%
\begin{tabular}{l l | ccccc | ccccc}
\toprule
& & \multicolumn{5}{c|}{Chengdu} & \multicolumn{5}{c}{Porto} \\
\cmidrule(lr){3-7} \cmidrule(lr){8-12}
$\Delta t_a$ & Method & MAE (m)$\downarrow$ & RMSE (m)$\downarrow$ & Acc (\%)$\uparrow$ & Recall (\%)$\uparrow$ & Prec (\%)$\uparrow$ & MAE (m)$\downarrow$ & RMSE (m)$\downarrow$ & Acc (\%)$\uparrow$ & Recall (\%)$\uparrow$ & Prec (\%)$\uparrow$ \\
\midrule
        & HMM + ShortestPath& 1785.1\std{42.0} & 1874.3\std{34.9} & 21.92\std{0.42} & 22.92\std{0.38} & 23.14\std{0.40} & 1673.8\std{42.9} & 1757.5\std{45.7} & 17.44\std{0.35} & 20.64\std{0.37} & 26.05\std{0.44} \\
        & Linear + HMM      & 1811.8\std{41.1} & 1902.4\std{35.1} & 21.31\std{0.28} & 23.84\std{0.39} & 27.55\std{0.40} & 927.3\std{23.9} & 1002.5\std{24.8} & 25.57\std{0.32} & 27.75\std{0.43} & 36.89\std{0.40} \\
\cmidrule(lr){2-12}
        & DHTR + HMM        & 1313.5\std{17.1} & 1509.6\std{23.9} & 29.84\std{0.20} & 40.19\std{0.28} & 36.16\std{0.24} & 899.6\std{17.5} & 1033.3\std{16.0} & 24.27\std{0.23} & 40.41\std{0.30} & 32.83\std{0.26} \\
        & AttnMove + Rule   & 726.3\std{12.7} & 1546.2\std{20.3} & 42.75\std{0.19} & 48.97\std{0.15} & 51.87\std{0.31} & 615.8\std{10.9} & 1061.7\std{20.8} & 34.57\std{0.17} & 33.81\std{0.32} & 52.14\std{0.28} \\
        & MTrajRec          & 637.8\std{8.4} & 1503.4\std{19.4} & 43.99\std{0.28} & 49.47\std{0.24} & 51.32\std{0.26} & 517.5\std{9.6} & 1027.0\std{14.8} & 35.93\std{0.24} & 40.99\std{0.24} & 51.84\std{0.21} \\
        & T3S + Decoder     & 645.0\std{7.9} & 1598.9\std{24.8} & 43.66\std{0.19} & 49.43\std{0.23} & 51.18\std{0.32} & 555.2\std{7.9} & 1028.6\std{19.2} & 34.94\std{0.17} & 39.11\std{0.35} & 50.53\std{0.28} \\
        & TERI + Decoder    & 606.5\std{10.0} & 1508.8\std{27.6} & 45.02\std{0.28} & 50.36\std{0.23} & 52.37\std{0.31} & 507.7\std{6.7} & 955.8\std{17.4} & 37.13\std{0.19} & 41.16\std{0.33} & 51.44\std{0.28} \\
        & TrajBERT + Decoder& 596.2\std{7.9} & 1498.1\std{24.0} & 45.59\std{0.18} & 50.86\std{0.29} & 53.92\std{0.24} & 486.0\std{6.8} & 924.1\std{17.4} & 37.98\std{0.16} & 41.06\std{0.31} & 52.36\std{0.34} \\
        & RNTrajRec         & 574.5\std{5.0} & 1419.4\std{19.5} & 48.03\std{0.24} & 52.14\std{0.20} & 55.08\std{0.14} & 467.7\std{5.5} & 899.7\std{11.8} & 40.23\std{0.12} & 43.35\std{0.21} & 56.46\std{0.13} \\
        & MM-STGED          & 510.0\std{4.4} & 1330.1\std{17.8} & 50.46\std{0.17} & 52.92\std{0.13} & 57.00\std{0.15} & 416.4\std{4.9} & 832.6\std{6.9} & 42.23\std{0.23} & 42.07\std{0.21} & 56.49\std{0.13} \\
        & PLMTrajRec        & 481.4\std{5.1} & 753.7\std{8.9} & 52.68\std{0.19} & 57.35\std{0.20} & 61.48\std{0.11} & 363.4\std{4.3} & 588.6\std{6.7} & 42.01\std{0.12} & 43.24\std{0.24} & 59.32\std{0.15} \\
        & TedTrajRec        & 499.0\std{7.4} & 776.4\std{11.6} & 51.87\std{0.13} & 56.49\std{0.19} & 60.16\std{0.13} & 373.8\std{5.4} & 604.9\std{8.6} & 42.06\std{0.25} & 43.09\std{0.14} & 58.71\std{0.20} \\
\cmidrule(lr){2-12}
        & w/o Rotary        & 431.7\std{4.0} & 714.4\std{9.1} & 54.61\std{0.21} & 61.31\std{0.17} & 63.85\std{0.20} & 339.3\std{3.6} & 577.7\std{6.4} & 45.95\std{0.15} & 49.91\std{0.25} & 65.98\std{0.23} \\
        & w/o Bisection     & 356.4\std{5.5} & 598.5\std{9.4} & 59.93\std{0.13} & 66.05\std{0.19} & \second{70.36\std{0.25}} & 276.0\std{6.1} & 485.1\std{6.8} & 48.67\std{0.20} & 51.69\std{0.14} & 69.44\std{0.20} \\
        & w/o Self-Distillation& \second{350.0\std{5.8}} & \second{591.3\std{9.5}} & \second{61.51\std{0.13}} & \second{67.36\std{0.16}} & 70.07\std{0.23} & \second{270.8\std{5.4}} & \second{472.5\std{7.0}} & \second{50.41\std{0.19}} & \second{53.43\std{0.10}} & \second{72.49\std{0.16}} \\
\multirow{-16}{*}{4 min} & \archname{}& \first{300.9\std{4.4}} & \first{545.0\std{5.5}} & \first{65.98\std{0.13}} & \first{72.15\std{0.15}} & \first{76.67\std{0.20}} & \first{235.9\std{2.3}} & \first{435.9\std{5.9}} & \first{53.18\std{0.27}} & \first{56.27\std{0.23}} & \first{75.80\std{0.11}} \\
\midrule
        & HMM + ShortestPath& 1355.3\std{25.8} & 1423.1\std{34.0} & 27.36\std{0.28} & 36.88\std{0.44} & 36.96\std{0.37} & 1134.6\std{26.2} & 1191.3\std{26.3} & 22.36\std{0.34} & 31.58\std{0.27} & 35.38\std{0.28} \\
        & Linear + HMM      & 1433.9\std{37.0} & 1669.8\std{31.4} & 33.62\std{0.35} & 34.17\std{0.35} & 36.66\std{0.44} & 734.3\std{16.2} & 971.8\std{21.5} & 37.13\std{0.29} & 38.42\std{0.37} & 47.42\std{0.31} \\
\cmidrule(lr){2-12}
        & DHTR + HMM        & 1218.0\std{18.9} & 1432.5\std{17.4} & 35.08\std{0.32} & 43.02\std{0.33} & 37.75\std{0.18} & 714.7\std{11.8} & 933.6\std{16.4} & 33.50\std{0.28} & 47.39\std{0.28} & 37.74\std{0.21} \\
        & AttnMove + Rule   & 548.0\std{9.9} & 1233.3\std{15.9} & 49.80\std{0.33} & 53.52\std{0.20} & 56.79\std{0.16} & 406.0\std{6.5} & 787.4\std{14.1} & 42.78\std{0.33} & 43.06\std{0.33} & 58.86\std{0.25} \\
        & MTrajRec          & 480.0\std{9.4} & 1508.3\std{21.6} & 51.33\std{0.25} & 54.77\std{0.20} & 55.43\std{0.34} & 342.1\std{6.4} & 736.4\std{9.2} & 43.87\std{0.21} & 45.72\std{0.22} & 55.13\std{0.18} \\
        & T3S + Decoder     & 472.0\std{8.5} & 1423.2\std{27.2} & 50.43\std{0.33} & 53.06\std{0.25} & 55.78\std{0.21} & 355.9\std{5.3} & 749.5\std{9.9} & 42.95\std{0.27} & 44.41\std{0.17} & 53.04\std{0.22} \\
        & TERI + Decoder    & 455.1\std{6.4} & 1345.8\std{26.2} & 53.28\std{0.20} & 55.05\std{0.17} & 57.50\std{0.32} & 335.6\std{5.9} & 756.2\std{11.4} & 44.36\std{0.28} & 45.91\std{0.15} & 55.36\std{0.19} \\
        & TrajBERT + Decoder& 432.7\std{7.9} & 1300.0\std{25.7} & 54.75\std{0.25} & 55.37\std{0.18} & 57.37\std{0.15} & 330.1\std{5.4} & 716.0\std{13.4} & 44.93\std{0.35} & 48.01\std{0.18} & 57.44\std{0.24} \\
        & RNTrajRec         & 400.2\std{4.9} & 1189.4\std{13.7} & 55.98\std{0.13} & 56.55\std{0.22} & 59.65\std{0.21} & 305.2\std{2.7} & 695.7\std{6.3} & 47.15\std{0.24} & 48.90\std{0.11} & 58.99\std{0.13} \\
        & MM-STGED          & 346.5\std{4.2} & 1092.3\std{15.0} & 56.83\std{0.14} & 58.24\std{0.24} & 61.61\std{0.10} & 276.0\std{2.6} & 623.7\std{8.1} & 49.33\std{0.20} & 47.57\std{0.20} & 58.38\std{0.20} \\
        & PLMTrajRec        & 328.1\std{4.5} & 563.2\std{6.5} & 60.19\std{0.24} & 62.84\std{0.22} & 65.81\std{0.17} & 247.0\std{3.2} & 453.3\std{4.9} & 49.59\std{0.22} & 50.71\std{0.23} & 61.74\std{0.18} \\
        & TedTrajRec        & 325.6\std{4.4} & 561.1\std{8.3} & 60.48\std{0.13} & 63.12\std{0.16} & 66.25\std{0.26} & 245.8\std{5.2} & 446.8\std{5.7} & 49.56\std{0.23} & 50.76\std{0.13} & 61.81\std{0.16} \\
\cmidrule(lr){2-12}
        & w/o Rotary        & 353.1\std{3.6} & 616.5\std{7.8} & 56.61\std{0.27} & 60.56\std{0.16} & 61.18\std{0.10} & 265.7\std{2.9} & 499.1\std{6.9} & 49.49\std{0.22} & 51.50\std{0.22} & 61.38\std{0.19} \\
        & w/o Bisection     & \second{242.5\std{4.1}} & \second{460.7\std{7.0}} & \second{71.91\std{0.25}} & \second{75.66\std{0.16}} & \second{77.55\std{0.19}} & \second{187.3\std{3.8}} & \second{373.7\std{5.3}} & \second{60.65\std{0.20}} & \second{61.86\std{0.26}} & \second{75.96\std{0.16}} \\
        & w/o Self-Distillation& 252.1\std{3.9} & 480.0\std{7.1} & 68.05\std{0.26} & 71.54\std{0.17} & 74.02\std{0.22} & 192.4\std{4.2} & 384.6\std{5.8} & 57.36\std{0.16} & 59.37\std{0.25} & 73.09\std{0.16} \\
\multirow{-16}{*}{2 min} & \archname{}& \first{204.2\std{2.1}} & \first{414.6\std{4.7}} & \first{75.51\std{0.14}} & \first{78.84\std{0.22}} & \first{80.63\std{0.21}} & \first{155.0\std{1.8}} & \first{336.2\std{5.2}} & \first{63.23\std{0.23}} & \first{64.52\std{0.18}} & \first{78.02\std{0.21}} \\
\midrule
        & HMM + ShortestPath& 795.6\std{16.2} & 887.2\std{20.7} & 31.44\std{0.37} & 55.90\std{0.42} & 49.84\std{0.37} & 795.3\std{17.5} & 901.9\std{24.5} & 29.69\std{0.38} & 40.33\std{0.29} & 40.67\std{0.32} \\
        & Linear + HMM      & 1063.5\std{21.8} & 1372.5\std{28.0} & 56.86\std{0.40} & 53.45\std{0.41} & 54.42\std{0.27} & 564.3\std{13.5} & 788.3\std{14.2} & 54.57\std{0.31} & 54.21\std{0.39} & 62.33\std{0.38} \\
\cmidrule(lr){2-12}
        & DHTR + HMM        & 898.6\std{11.8} & 1059.7\std{20.5} & 42.44\std{0.18} & 52.87\std{0.21} & 41.04\std{0.18} & 643.3\std{11.4} & 906.5\std{17.9} & 44.38\std{0.31} & 56.43\std{0.32} & 47.18\std{0.17} \\
        & AttnMove + Rule   & 303.4\std{5.1} & 1081.1\std{18.9} & 63.35\std{0.23} & 65.23\std{0.21} & 65.52\std{0.25} & 257.0\std{5.1} & 510.8\std{7.3} & 57.23\std{0.30} & 56.08\std{0.30} & 65.42\std{0.22} \\
        & MTrajRec          & 297.4\std{4.9} & 1022.6\std{15.7} & 65.06\std{0.16} & 65.20\std{0.22} & 68.50\std{0.25} & 178.1\std{2.8} & 469.0\std{9.3} & 57.29\std{0.23} & 56.66\std{0.31} & 64.85\std{0.17} \\
        & T3S + Decoder     & 296.0\std{5.5} & 1054.5\std{20.3} & 64.33\std{0.35} & 65.93\std{0.31} & 64.45\std{0.31} & 175.4\std{2.6} & 472.1\std{5.8} & 57.60\std{0.17} & 57.62\std{0.29} & 63.91\std{0.29} \\
        & TERI + Decoder    & 296.3\std{5.6} & 1014.7\std{15.9} & 64.99\std{0.23} & 65.37\std{0.28} & 67.24\std{0.20} & 180.5\std{2.5} & 461.9\std{7.8} & 56.74\std{0.32} & 58.00\std{0.15} & 64.52\std{0.25} \\
        & TrajBERT + Decoder& 282.4\std{4.2} & 975.5\std{14.3} & 66.37\std{0.23} & 67.75\std{0.29} & 66.63\std{0.21} & 173.1\std{2.4} & 467.8\std{8.8} & 58.13\std{0.22} & 58.09\std{0.32} & 66.40\std{0.21} \\
        & RNTrajRec         & 275.0\std{3.6} & 980.9\std{11.7} & 68.85\std{0.22} & 68.57\std{0.18} & 70.17\std{0.19} & 162.4\std{1.4} & 448.7\std{4.5} & 59.65\std{0.21} & 59.38\std{0.22} & 65.53\std{0.25} \\
        & MM-STGED          & 231.0\std{2.7} & 889.7\std{7.6} & 68.37\std{0.21} & 69.91\std{0.11} & 70.51\std{0.24} & 164.4\std{1.7} & 443.2\std{6.0} & 60.44\std{0.17} & 60.28\std{0.12} & 65.23\std{0.15} \\
        & PLMTrajRec        & 209.7\std{2.7} & 388.7\std{5.3} & 72.16\std{0.14} & 74.60\std{0.19} & 75.89\std{0.11} & 139.5\std{1.4} & 290.6\std{3.1} & 62.57\std{0.24} & 60.37\std{0.21} & 69.25\std{0.18} \\
        & TedTrajRec        & 202.6\std{3.8} & 378.4\std{5.1} & 72.67\std{0.19} & 75.14\std{0.26} & 76.48\std{0.13} & 134.6\std{2.5} & 284.4\std{5.0} & 62.98\std{0.14} & 60.93\std{0.17} & 70.19\std{0.22} \\
\cmidrule(lr){2-12}
        & w/o Rotary        & 241.9\std{3.0} & 505.4\std{5.3} & 67.72\std{0.28} & 69.04\std{0.22} & 69.85\std{0.14} & 166.2\std{1.7} & 363.5\std{4.7} & 59.17\std{0.24} & 59.37\std{0.24} & 65.40\std{0.19} \\
        & w/o Bisection     & \second{158.9\std{2.8}} & \second{343.6\std{5.7}} & \second{79.53\std{0.17}} & \second{80.38\std{0.20}} & \second{82.02\std{0.11}} & \second{108.4\std{2.4}} & \second{251.6\std{3.7}} & \second{69.86\std{0.26}} & \second{69.38\std{0.13}} & \second{78.90\std{0.23}} \\
        & w/o Self-Distillation& 163.3\std{3.6} & 359.6\std{6.2} & 76.34\std{0.14} & 78.18\std{0.20} & 79.49\std{0.10} & 112.7\std{2.3} & 266.9\std{4.6} & 67.39\std{0.23} & 67.09\std{0.14} & 76.34\std{0.22} \\
\multirow{-16}{*}{1 min} & \archname{}& \first{148.2\std{2.1}} & \first{322.9\std{3.6}} & \first{82.87\std{0.17}} & \first{82.97\std{0.20}} & \first{84.57\std{0.16}} & \first{100.8\std{1.2}} & \first{236.0\std{3.3}} & \first{72.40\std{0.16}} & \first{71.58\std{0.14}} & \first{80.10\std{0.14}} \\
\bottomrule
\end{tabular}
}

  \caption{Trajectory recovery accuracy on Chengdu and Porto. \first{Bold} and \second{underline} indicate best and second best results.}
  \label{tab:traj-rec}
\end{table*}

\begin{figure*}[!t]
  \centering
  \begin{subfigure}[b]{0.19\textwidth}
    \centering
    \pgfplotstableread{
x       y4      y2      y1
5       265.6   192.8   119.3
10      244.0   165.9   111.3
15      235.9   155.0   100.8
30      258.9   184.3   117.6
60      302.9   237.2   143.4
}\datatable
\resizebox{\textwidth}{!}{%
\begin{tikzpicture}
\begin{axis}[hp axis, hp legend, xticklabels from table={\datatable}{x}]
\hpcurves
\hpdashed{2}
\end{axis}
\end{tikzpicture}%
}
    \vspace{-10pt}
    \caption{$\lambda_{\min}^{(\mathrm{t})}$ (s)}
    \label{fig:hp-lambda-min-t}
  \end{subfigure}
  \hfill
  \begin{subfigure}[b]{0.19\textwidth}
    \centering
    \pgfplotstableread{
x       y4      y2      y1
10      314.9   224.5   143.3
20      246.1   175.0   109.7
30      235.9   155.0   100.8
45      242.9   162.7   104.8
60      263.3   184.7   117.0
}\datatable
\resizebox{\textwidth}{!}{%
\begin{tikzpicture}
\begin{axis}[hp axis, xticklabels from table={\datatable}{x}]
\hpcurves
\hpdashed{2}
\end{axis}
\end{tikzpicture}%
}
    \vspace{-10pt}
    \caption{$\lambda_{\max}^{(\mathrm{t})}$ (min)}
    \label{fig:hp-lambda-max-t}
  \end{subfigure}
  \hfill
  \begin{subfigure}[b]{0.19\textwidth}
    \centering
    \pgfplotstableread{
x       y4      y2      y1
1       280.6   193.0   128.9
5       257.1   165.6   108.9
10      235.9   155.0   100.8
25      254.3   179.1   117.9
50      310.3   234.7   141.0
}\datatable
\resizebox{\textwidth}{!}{%
\begin{tikzpicture}
\begin{axis}[hp axis, xticklabels from table={\datatable}{x}]
\hpcurves
\hpdashed{2}
\end{axis}
\end{tikzpicture}%
}
    \vspace{-10pt}
    \caption{$\lambda_{\min}^{(\mathrm{s})}$ (m)}
    \label{fig:hp-lambda-min-s}
  \end{subfigure}
  \hfill
  \begin{subfigure}[b]{0.19\textwidth}
    \centering
    \pgfplotstableread{
x       y4      y2      y1
1       307.6   228.2   137.6
2       262.6   180.3   115.6
5       235.9   155.0   100.8
10      237.9   157.0   106.8
15      274.8   185.6   119.1
}\datatable
\resizebox{\textwidth}{!}{%
\begin{tikzpicture}
\begin{axis}[hp axis, xticklabels from table={\datatable}{x}]
\hpcurves
\hpdashed{2}
\end{axis}
\end{tikzpicture}%
}
    \vspace{-10pt}
    \caption{$\lambda_{\max}^{(\mathrm{s})}$ (km)}
    \label{fig:hp-lambda-max-s}
  \end{subfigure}
  \hfill
  \begin{subfigure}[b]{0.19\textwidth}
    \centering
    \pgfplotstableread{
x       y4      y2      y1
2       265.5   187.2   115.2
4       235.9   155.0   100.8
8       250.9   166.3   107.4
16      271.5   195.6   129.8
}\datatable
\resizebox{\textwidth}{!}{%
\begin{tikzpicture}
\begin{axis}[hp axis, xticklabels from table={\datatable}{x}]
\hpcurves
\hpdashed{1}
\end{axis}
\end{tikzpicture}%
}
    \vspace{-10pt}
    \caption{$K$}
    \label{fig:hp-K}
  \end{subfigure}
  \\[4pt]
  \begin{subfigure}[b]{0.19\textwidth}
    \centering
    \pgfplotstableread{
x       y4      y2      y1
0.1     256.2   176.8   109.6
0.3     235.9   155.0   100.8
0.5     245.2   156.5   103.9
1       251.1   180.5   108.7
3       302.5   224.6   123.8
}\datatable
\resizebox{\textwidth}{!}{%
\begin{tikzpicture}
\begin{axis}[hp axis, xticklabels={$0.1$, $0.3$, $0.5$, $1$, $3$}]
\hpcurves
\hpdashed{1}
\end{axis}
\end{tikzpicture}%
}
    \vspace{-10pt}
    \caption{$\gamma$}
    \label{fig:hp-gamma}
  \end{subfigure}
  \hfill
  \begin{subfigure}[b]{0.19\textwidth}
    \centering
    \pgfplotstableread{
x       y4      y2      y1
0.9     260.1   194.0   113.7
0.99    253.1   162.9   101.8
0.999   235.9   155.0   100.8
0.9999  248.7   181.1   109.5
}\datatable
\resizebox{\textwidth}{!}{%
\begin{tikzpicture}
\begin{axis}[hp axis, xticklabels={$0.9$, $0.99$, $0.999$, $0.9999$}]
\hpcurves
\hpdashed{2}
\end{axis}
\end{tikzpicture}%
}
    \vspace{-10pt}
    \caption{$\mu$}
    \label{fig:hp-mu}
  \end{subfigure}
  \hfill
  \begin{subfigure}[b]{0.19\textwidth}
    \centering
    \pgfplotstableread{
x       y4      y2      y1
2       295.7   197.9   132.3
4       235.9   155.0   100.8
6       215.8   146.4   92.5
8       212.1   144.9   93.5
10      217.4   142.8   95.8
}\datatable
\resizebox{\textwidth}{!}{%
\begin{tikzpicture}
\begin{axis}[hp axis, xticklabels from table={\datatable}{x}]
\hpcurves
\hpdashed{1}
\end{axis}
\end{tikzpicture}%
}
    \vspace{-10pt}
    \caption{$N_L$}
    \label{fig:hp-NL}
  \end{subfigure}
  \hfill
  \begin{subfigure}[b]{0.19\textwidth}
    \centering
    \pgfplotstableread{
x       y4      y2      y1
64      293.4   195.2   132.1
128     235.9   155.0   100.8
256     227.1   144.5   96.9
512     217.1   146.6   95.4
}\datatable
\resizebox{\textwidth}{!}{%
\begin{tikzpicture}
\begin{axis}[hp axis, xticklabels from table={\datatable}{x}]
\hpcurves
\hpdashed{1}
\end{axis}
\end{tikzpicture}%
}
    \vspace{-10pt}
    \caption{$d$}
    \label{fig:hp-d}
  \end{subfigure}
  \hfill
  \begin{subfigure}[b]{0.19\textwidth}
    \centering
    \pgfplotstableread{
x       y4      y2      y1
1       276.6   190.7   119.8
2       257.0   163.9   105.4
4       235.9   155.0   100.8
8       231.1   147.5   98.4
16      231.1   151.8   95.3
}\datatable
\resizebox{\textwidth}{!}{%
\begin{tikzpicture}
\begin{axis}[hp axis, xticklabels from table={\datatable}{x}]
\hpcurves
\hpdashed{2}
\end{axis}
\end{tikzpicture}%
}
    \vspace{-10pt}
    \caption{$H$}
    \label{fig:hp-H}
  \end{subfigure}
  \caption{Hyper-parameter sensitivity on Porto, evaluated on MAE (m). Dashed lines mark the chosen values.}
  \label{fig:hp-sensitivity}
\end{figure*}
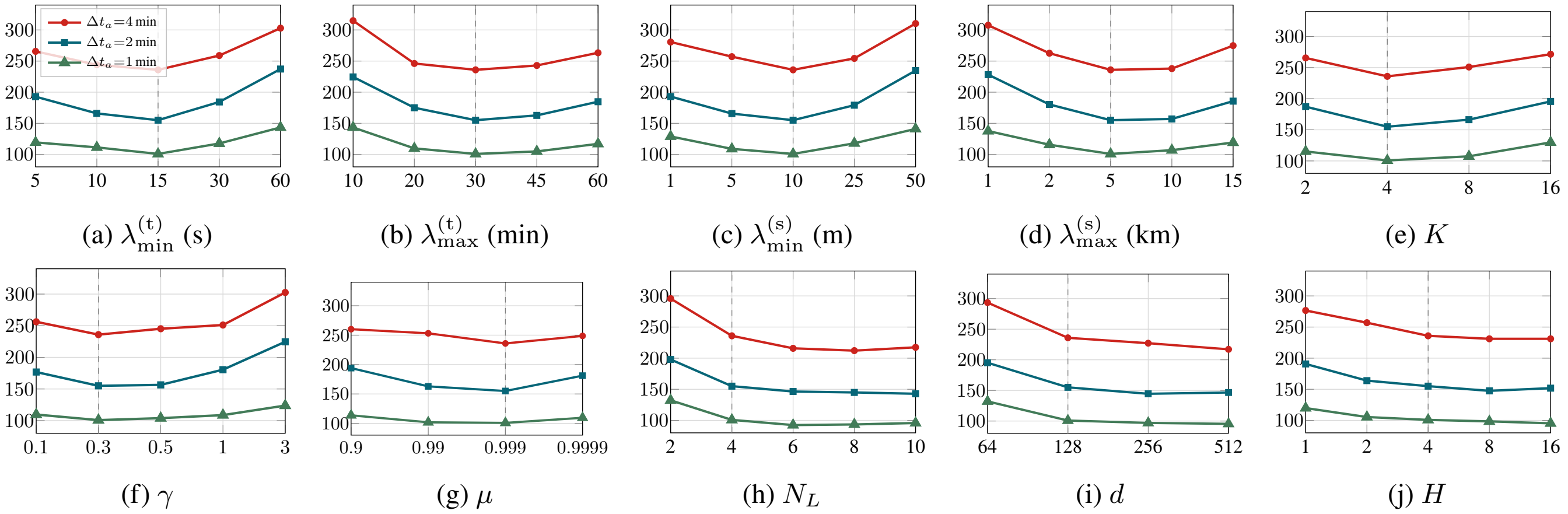

\subsection{Experimental Settings}
\label{sec:exp-settings}
\paragraph{Trajectory recovery settings.}
We simulate the scenario where only sparse trajectories are available for training by constructing three experimental variants where trajectories with progressively sparse sampling intervals are available: $\Delta t_a \in \{4, 2, 1\}$ minutes.
For each variant, training trajectories are obtained by downsampling the standardized 15-second trajectories to $\Delta t_a$ (Appendix~\ref{sec:app-downsampling}).
We sort all trajectories by their starting timestamp and split them into training and test sets with an 8:2 ratio, reserving the last 10\% of the training set for validation.
At test time, models recover sparse trajectories from $\Delta t_a$ to a target sampling interval of $\Delta t_d = 15$ seconds.

\paragraph{Model configurations.}
\archname{} is trained with its cross-rate self-distillation objective directly on trajectories at $\Delta t_a$, without requiring paired data at different sampling intervals.
In contrast, the other learning-based methods covered require source--target trajectory pairs for training. Thus, for each variant, we train them with a source sampling interval of $2\Delta t_a$ and a target of $\Delta t_a$, which we found to be most effective for these methods.
Apart from this sampling interval choice, we configure every comparison method according to the optimal settings as reported by its authors.
Since we assume that no dense trajectories are available during training, map-matching for the training set is performed on the sparse trajectories at $\Delta t_a$ rather than on 15-second trajectories.
Each experiment is repeated 5 times, and the mean and standard deviation of each metric are reported.
We do not fix the random seed and leave it to PyTorch's default random behavior, so the five repetitions differ in their random initialization and data ordering.

The full set of hyper-parameters of \archname{} is as follows.
For the trajectory rotary encoding, the minimum and maximum temporal wavelengths $\lambda_{\min}^{(\mathrm{t})}$ and $\lambda_{\max}^{(\mathrm{t})}$ are set to 15\,s and 30\,min, the minimum and maximum spatial wavelengths $\lambda_{\min}^{(\mathrm{s})}$ and $\lambda_{\max}^{(\mathrm{s})}$ are set to 10\,m and 5\,km, and the number of spatial directions $K$ is set to 4.
The encoder uses $N_L = 4$ layers, $H = 4$ attention heads, a per-head dimensionality $d = 128$, a feed-forward hidden dimensionality $d_\mathrm{ff} = 256$, and a dropout rate of 0.1.
For cross-rate self-distillation, we set the distillation weight to $\gamma = 0.3$, the EMA decay to $\mu = 0.999$, and the teacher hold-out fraction to $\rho = 0.25$.
We optimize with Adam with a learning rate of $10^{-3}$, $\beta_1 = 0.9$, $\beta_2 = 0.999$, and a batch size of 32, with early stopping at a patience of 10 epochs.

\paragraph{Evaluation metrics.}
Following existing studies~\citep{ren2021mtrajrec, chen2023rntrajrec, wei2024micro, wei2025plmtrajrec}, we use five metrics to evaluate trajectory recovery accuracy.
For coordinate recovery, we use Mean Absolute Error (MAE) and Root Mean Square Error (RMSE), both in meters. 
For road segment recovery, we use Accuracy (Acc), Recall, and Precision (Prec). Details are provided in Appendix~\ref{sec:app-metrics}.

\subsection{Performance Comparison}
\label{sec:performance-comparison}

Table~\ref{tab:traj-rec} reports the trajectory recovery accuracy on the Chengdu and Porto datasets.
The learning-based methods that are trained on $2\Delta t_a \to \Delta t_a$ pairs constructed from available sparse trajectories face a distribution mismatch at test time when recovering to the much shorter 15-second target interval, which limits their accuracy.
\archname, which requires only sparse trajectories at $\Delta t_a$ for training, achieves the best performance across all settings and evaluation metrics on both datasets with substantial margins.
\archname's advantage is smallest at the densest 1-minute interval and larger at the sparser intervals, where the gap between the sampling intervals seen during training and the 15-second test target is large.
This trend is consistent across both datasets and provides evidence that \archname{} achieves its design goal of generalizing to sampling intervals shorter than those seen during training.
For reference, Appendix~\ref{sec:app-config-ref} reports method performance under the dense-data training setting, where dense trajectories at $\Delta t_d$ are available, allowing the learning-based methods to be trained directly on $\Delta t_a \to \Delta t_d$ pairs.

\subsection{Model Analysis}
\paragraph{Ablation study.}
Table~\ref{tab:traj-rec} includes several variants of \archname, each removing one innovation.
\textit{w/o Rotary} removes the trajectory rotary encoding layer, \textit{w/o Bisection} recovers in a single pass instead of from sparse to dense, and \textit{w/o Self-Distillation} trains with only the supervised fold-back term.
The results confirm the contribution of each removed innovation to the full \archname.
w/o Rotary leads to a substantial drop in performance across all settings and metrics on both datasets, which confirms that the trajectory rotary encoding layer is the key component enabling \archname{} to generalize to sampling intervals shorter than those seen during training.
Removing any of the other two innovations also reduces accuracy.

\paragraph{Hyper-parameter sensitivity.}
Figure~\ref{fig:hp-sensitivity} shows the hyper-parameter sensitivity on the Porto dataset.
1) The minimum and maximum wavelengths define the frequency range of the trajectory rotary encoding layer.
The frequency range needs to cover both the smallest and the largest relative temporal and spatial distances relevant to the data.
When the range is too narrow, the encoding lacks coverage over distance scales that the model needs to distinguish.
When the range is too wide, the available dimension pairs are spread over frequencies that are rarely activated meaningfully, lowering the resolution at useful scales.
2) Considering the number of spatial directions $K$, too few directions cannot adequately capture spatial displacements along different orientations, while too many directions decreases the number of frequencies per direction, limiting the frequency resolution within each direction.
3) The distillation weight $\gamma$ balances the supervised fold-back loss against the cross-rate self-distillation loss, and the EMA decay $\mu$ controls how fast the teacher tracks the student.
When either is too small, the model receives too weak or too noisy a self-distillation signal from the teacher.
When either is too large, the model over-trusts the teacher and lets its wrong targets propagate into the training.
4) Considering the model capacity parameters, increasing the number of encoder layers $N_L$, the per-head dimensionality $d$, or the number of attention heads $H$ beyond the optimum ones we choose improves performance but with diminishing returns, while the computational cost of the model grows.

\section{Conclusion}
Vehicle GPS trajectories are commonly sparse, with sampling intervals too long to preserve fine-grained vehicle movement.
Trajectory recovery addresses this by recovering dense trajectories with short sampling intervals from sparse ones.
Existing learning-based recovery methods rely on dense trajectories for training, which are often unavailable in practice.
We propose \archname, a learning-based trajectory recovery method that generalizes to output recovered trajectories with sampling intervals that are shorter than those seen in the trajectory data used for training, thus requiring only sparse trajectories for training.
\archname{} is an encoder-only Transformer built around three innovations that combine to enable this generalization.
Its trajectory rotary encoding layer turns recovery to a shorter interval into an interpolation within a range of relative features seen during training.
Its cross-rate self-distillation objective lets the model learn the dataset's collective movement, with a teacher recovering from a denser sampling teaching a student to recover from a sparser one.
Its bisection recovery procedure fills in missing points from sparse to dense in halving steps, each a small upsampling within the range seen during training.
Experiments on two real-world trajectory datasets show that \archname{} outperforms existing methods by substantial margins when only sparse trajectories are available for training, and an ablation study confirms that all three innovations contribute to its ability to generalize to shorter sampling intervals.

\bibliography{references}

\clearpage
\appendix

\section{Architecture Details}
\label{sec:arch-details}

\paragraph{Input embedding.}
\archname{} takes as input a sequence of $L$ positions, each with a timestamp $t_i$ and either known coordinates $c_i \in \R^2$ or a masked indicator.
Each position is represented by a $dH$-dimensional embedding, where $d$ is the per-head dimensionality and $H$ is the number of attention heads.
A learned linear projection $f_\mathrm{emb}\colon \R^2 \to \R^{dH}$ maps known coordinates, and a learnable mask token $\vm \in \R^{dH}$ stands in for masked positions:
\begin{equation}
\vh_i = \begin{cases}
  f_\mathrm{emb}(c_i) & \text{if position } i \text{ is unmasked} \\
  \vm                  & \text{if position } i \text{ is masked}
\end{cases}
\end{equation}
For masked positions, the coordinates are set to zero for the trajectory rotary encoding computation.

\paragraph{Layer structure.}
The sequence $\mX = (\vh_1, \ldots, \vh_L) \in \R^{L \times dH}$ is processed by a stack of identical pre-norm Transformer encoder layers. Each layer computes:
\begin{equation}
\begin{aligned}
\mX' &= \mX + \mathrm{Attention}(\mathrm{LayerNorm}(\mX),\; \vt,\; \vc) \\
\mX'' &= \mX' + \mathrm{FFN}(\mathrm{LayerNorm}(\mX')),
\end{aligned}
\label{eq:encoder-layer}
\end{equation}
where $\vt = (t_1, \ldots, t_L)$ and $\vc = (c_1, \ldots, c_L)$ are passed to every layer for the trajectory rotary encoding computation.

\paragraph{Multi-head attention.}
The attention sub-layer performs multi-head self-attention with $H$ heads.
Queries, keys, and values are obtained from $\mathrm{LayerNorm}(\mX)$ via learned projections:
\begin{equation}
\begin{split}
\mQ &= \mathrm{LayerNorm}(\mX)\, \mW_Q \\
\mK &= \mathrm{LayerNorm}(\mX)\, \mW_K \\
\mV &= \mathrm{LayerNorm}(\mX)\, \mW_V,
\end{split}
\end{equation}
where $\mW_Q, \mW_K, \mW_V \in \R^{dH \times dH}$.
Each result is reshaped into $H$ heads of dimension $d$, yielding per-head matrices $\mQ^{(h)}, \mK^{(h)}, \mV^{(h)} \in \R^{L \times d}$.

For each head $h$, the trajectory rotary encoding of \Secref{sec:tre} rotates the per-head query and key matrices $\mQ^{(h)}$ and $\mK^{(h)}$ by the temporal and spatial angles it derives from the timestamps $\vt$ and coordinates $\vc$, producing $\tilde{\mQ}^{(h)}$ and $\tilde{\mK}^{(h)}$ through Eq.~\ref{eq:rotation}.

The output of each head is:
\begin{equation}
\mathrm{head}_h = \mathrm{Dropout}\!\left(\mathrm{softmax}\!\left(\frac{\tilde{\mQ}^{(h)} \tilde{\mK}^{(h)\top}}{\sqrt{d}}\right)\right) \mV^{(h)},
\end{equation}
where the dropout rate is 0.1.
All head outputs are concatenated and projected back via a learned output projection $\mW_O \in \R^{dH \times dH}$:
\begin{equation}
\begin{split}
\mathrm{Attention}&(\mathrm{LayerNorm}(\mX),\; \vt,\; \vc) \\
&= [\mathrm{head}_1;\; \ldots;\; \mathrm{head}_H]\, \mW_O
\end{split}
\end{equation}

\paragraph{Feed-forward network.}
The feed-forward sub-layer applies two linear transformations with a GELU activation and dropout (same rate as above):
\begin{equation}
\mathrm{FFN}(\vx) = \mW_2 \, \mathrm{Dropout}(\mathrm{GELU}(\mW_1 \vx + \vb_1)) + \vb_2,
\end{equation}
where $\mW_1 \in \R^{dH \times d_\mathrm{ff}}$, $\mW_2 \in \R^{d_\mathrm{ff} \times dH}$, and $d_\mathrm{ff} = 256$ is the feed-forward hidden dimensionality. Dropout is also applied after the second linear transformation.

\paragraph{Full model.}
The full \archname{} model stacks $N_L$ identical pre-norm Transformer encoder layers (Eq.~\ref{eq:encoder-layer}), all sharing a single set of trajectory rotary encoding frequencies (Eqs.~\ref{eq:temporal-freq}, \ref{eq:spatial-freq}) and learnable spatial directions (Eq.~\ref{eq:directions}). Each layer has its own learned parameters for the attention projections and output projection, layer normalizations, and feed-forward network. Let $\vx_i^{(N_L)} \in \R^{dH}$ denote the output of the final encoder layer at position $i$.
A layer normalization followed by the output linear projection $f_\mathrm{out}\colon \R^{dH} \to \R^2$ yields the predicted coordinates $\hat{c}_i \in \R^2$ for every position $i$:
\begin{equation}
\hat{c}_i = f_\mathrm{out}\!\left(\mathrm{LayerNorm}\!\left(\vx_i^{(N_L)}\right)\right)
\label{eq:output}
\end{equation}

\begin{algorithm}[!b]
\caption{Cross-rate self-distillation training}
\label{alg:cross-rate}
\textbf{Input}: training trajectories at the available interval $\Delta t_a$\\
\textbf{Parameter}: distillation weight $\gamma$, EMA decay $\mu$, hold-out fraction $\rho$\\
\textbf{Output}: trained student weights $\psi$
\begin{algorithmic}[1]
\STATE initialize student $\psi$; teacher $\bar{\psi} \leftarrow \psi$
\REPEAT
\FOR{each minibatch of trajectories}
\STATE form $\mathcal{A}$, $\mathcal{S} \subset \mathcal{A}$, and $\mathcal{B}$ for each trajectory (\Secref{sec:train})
\STATE $\hat{c} \leftarrow$ student recovery conditioned on $\mathcal{S}$
\STATE $\tilde{c} \leftarrow$ teacher recovery conditioned on $\mathcal{A}$ \COMMENT{stop-gradient}
\STATE compute reliability weights $w_i$ over $\mathcal{B}$ (Appendix~\ref{sec:app-reliability})
\STATE update $\psi$ by a gradient step on $\Ls_\mathrm{fold} + \gamma\,\Ls_\mathrm{distill}$ (Eqs.~\ref{eq:fold} and~\ref{eq:distill})
\STATE update teacher $\bar{\psi}$ by EMA (Eq.~\ref{eq:ema}) \COMMENT{not a gradient step}
\ENDFOR
\UNTIL{the validation metric stops improving}
\STATE \textbf{return} $\psi$
\end{algorithmic}
\end{algorithm}

\section{Cross-Rate Self-Distillation Details}
\label{sec:app-distill}

\subsection{Teacher Update}
\label{sec:app-teacher}
We keep a teacher whose weights $\bar{\psi}$ are an exponential moving average of the student weights $\psi$, initialized as a copy of the student and updated after every step as:
\begin{equation}
\bar{\psi} \leftarrow \mu\,\bar{\psi} + (1-\mu)\,\psi \quad \mu = 0.999 ,
\label{eq:ema}
\end{equation}
which gives a steadier and more reliable estimate of the collective movement than the student at any single step~\citep{tarvainen2017mean}.

\subsection{Reliability Weighting}
\label{sec:app-reliability}
The reliability weight $w_i$ in the distillation term (Eq.~\ref{eq:distill}) down-weights the denser positions where the teacher target is not trustworthy, and we estimate it separately from the targets.
For each trajectory $\gT$, we hold out a fraction $\rho$ of its observed points, the set $\mathcal{H} \subset \mathcal{A}$, and let the teacher recover them from the remaining observed points $\mathcal{A} \setminus \mathcal{H}$.
The teacher's mean squared error on this held-out set,
\begin{equation}
e_\gT = \frac{1}{|\mathcal{H}|} \sum_{i \in \mathcal{H}} \| \tilde{c}_i - c_i \|^2 ,
\label{eq:holdout-error}
\end{equation}
measures how reliably it recovers $\gT$, with $\tilde{c}_i$ the teacher recovery and $c_i$ the observed coordinates.
All denser positions of $\gT$ then share a single weight that decreases with this error:
\begin{equation}
w_i \propto \exp(-e_\gT / \tilde{e}) ,
\label{eq:reliability-weight}
\end{equation}
where $\tilde{e}$ is the median held-out error across the batch and the weights are rescaled to unit mean over $\mathcal{B}$, so the distillation term keeps the scale set by $\gamma$.
A trajectory whose held-out points the teacher recovers well is therefore trusted more at its denser positions, and one it recovers poorly is trusted less.

\subsection{Training Procedure}
\label{sec:app-training}
Algorithm~\ref{alg:cross-rate} gives the full training step.
The teacher's recovery enters the distillation term under a stop-gradient, and the teacher changes only through its EMA update after the student's gradient step, never through the gradient.
It is therefore a fixed target rather than a second trainable model, which keeps the student and teacher from collapsing together.

\section{Additional Results}

\subsection{Performance Under the Dense-Data Training Setting}
\label{sec:app-config-ref}

\begin{table*}[!t]
  \centering
  \setlength{\tabcolsep}{4.2pt}
  \resizebox{1.0\linewidth}{!}{%
\begin{tabular}{l l | ccccc | ccccc}
\toprule
& & \multicolumn{5}{c|}{Chengdu} & \multicolumn{5}{c}{Porto} \\
\cmidrule(lr){3-7} \cmidrule(lr){8-12}
$\Delta t_a$ & Method & MAE (m)$\downarrow$ & RMSE (m)$\downarrow$ & Acc (\%)$\uparrow$ & Recall (\%)$\uparrow$ & Prec (\%)$\uparrow$ & MAE (m)$\downarrow$ & RMSE (m)$\downarrow$ & Acc (\%)$\uparrow$ & Recall (\%)$\uparrow$ & Prec (\%)$\uparrow$ \\
\midrule
        & HMM + ShortestPath& 939.3 & 1047.7 & 26.85 & 28.64 & 29.55 & 886.9 & 941.5 & 20.19 & 26.22 & 33.51 \\
        & Linear + HMM      & 974.5 & 1145.4 & 26.42 & 30.45 & 36.15 & 489.3 & 637.3 & 32.23 & 36.09 & 49.80 \\
\cmidrule(lr){2-12}
        & DHTR + HMM        & 673.6 & 911.3 & 41.48 & 57.34 & 50.48 & 456.7 & 627.1 & 32.02 & 58.29 & 45.61 \\
        & AttnMove + Rule   & 358.2 & 916.7 & 63.43 & 73.97 & 78.72 & 310.0 & 621.3 & 49.31 & 48.62 & 78.03 \\
        & MTrajRec          & 315.1 & 904.4 & 65.79 & 75.14 & 78.42 & 266.1 & 590.1 & 52.36 & \second{60.39} & 77.28 \\
        & T3S + Decoder     & 318.2 & 926.3 & 65.60 & 75.26 & 78.14 & 270.4 & 594.9 & 52.24 & 60.24 & 77.80 \\
        & TERI + Decoder    & 309.2 & 903.8 & 66.42 & 75.59 & 78.36 & 253.9 & 558.3 & 53.59 & 60.02 & 78.26 \\
        & TrajBERT + Decoder& 310.7 & 911.4 & 66.09 & 75.38 & 78.59 & 251.8 & 560.1 & 52.98 & 60.12 & 77.93 \\
        & RNTrajRec         & 306.1 & 886.0 & 67.66 & 75.59 & 79.97 & 248.1 & 549.1 & 54.59 & \first{60.42} & 79.20 \\
        & MM-STGED          & 266.2 & 829.7 & 70.64 & 76.04 & 81.63 & 222.8 & 510.4 & 57.30 & 59.48 & 80.21 \\
        & PLMTrajRec        & \second{262.8} & \first{483.0} & \first{74.12} & \first{79.63} & \first{86.46} & \first{200.9} & \first{376.9} & \first{57.61} & 59.15 & \first{82.19} \\
        & TedTrajRec        & 264.7 & \second{487.5} & \second{73.52} & \second{78.83} & \second{85.46} & \second{202.6} & \second{380.9} & \second{57.45} & 58.85 & \second{81.09} \\
\cmidrule(lr){2-12}
\multirow{-13}{*}{4 min} & \archname{}& \first{259.4} & 491.6 & 69.85 & 76.17 & 81.03 & 205.7 & 389.5 & 55.94 & 59.26 & 79.83 \\
\midrule
        & HMM + ShortestPath& 754.1 & 826.2 & 33.85 & 47.89 & 48.31 & 647.3 & 747.0 & 27.30 & 40.05 & 46.00 \\
        & Linear + HMM      & 816.9 & 1054.7 & 43.78 & 45.35 & 48.77 & 408.7 & 609.8 & 49.35 & 50.45 & 63.87 \\
\cmidrule(lr){2-12}
        & DHTR + HMM        & 662.0 & 912.2 & 47.17 & 60.16 & 51.73 & 385.3 & 578.0 & 43.76 & 65.25 & 52.10 \\
        & AttnMove + Rule   & 291.1 & 764.8 & 71.98 & 77.42 & 80.67 & 213.4 & 468.5 & 61.39 & 60.90 & \first{82.98} \\
        & MTrajRec          & 254.5 & 885.7 & 74.52 & 78.25 & 81.09 & 179.9 & 451.5 & 61.65 & 65.65 & 78.99 \\
        & T3S + Decoder     & 242.2 & 857.5 & 74.62 & 78.95 & 81.79 & 181.3 & 461.2 & 61.75 & 65.53 & 79.14 \\
        & TERI + Decoder    & 239.0 & 823.7 & 75.32 & 78.74 & 81.38 & 178.3 & 443.9 & 62.14 & 65.39 & 79.18 \\
        & TrajBERT + Decoder& 235.0 & 813.7 & 75.20 & 78.69 & 81.53 & 177.9 & 441.2 & 62.34 & 65.66 & 79.02 \\
        & RNTrajRec         & 218.5 & 757.0 & 75.80 & 79.35 & 81.86 & 171.3 & 433.9 & 63.39 & 65.84 & 79.25 \\
        & MM-STGED          & 197.2 & 696.0 & 78.14 & 80.06 & 83.58 & 152.5 & 400.8 & 65.69 & 66.15 & 80.74 \\
        & PLMTrajRec        & \second{187.4} & \second{366.2} & \second{81.76} & \second{84.31} & \second{88.38} & \second{141.9} & \first{294.6} & \second{66.40} & \second{66.52} & \second{82.14} \\
        & TedTrajRec        & \first{185.9} & \first{365.7} & \first{82.06} & \first{84.56} & \first{88.58} & \first{140.7} & \second{297.6} & \first{66.70} & \first{66.72} & 81.74 \\
\cmidrule(lr){2-12}
\multirow{-13}{*}{2 min} & \archname{}& 190.1 & 375.4 & 77.48 & 80.73 & 83.12 & 145.2 & 303.8 & 64.73 & 65.90 & 79.92 \\
\midrule
        & HMM + ShortestPath& 529.7 & 638.2 & 35.92 & 67.92 & 60.16 & 527.2 & 659.3 & 34.75 & 48.46 & 48.67 \\
        & Linear + HMM      & 707.4 & 1005.2 & 68.59 & 65.66 & 66.67 & 368.3 & 571.1 & 66.17 & 64.72 & 75.22 \\
\cmidrule(lr){2-12}
        & DHTR + HMM        & 584.7 & 750.4 & 51.09 & 63.40 & 50.14 & 420.4 & 625.8 & 52.98 & 69.60 & 57.17 \\
        & AttnMove + Rule   & 194.4 & 752.6 & 79.60 & 81.55 & 82.75 & 156.6 & 360.7 & 72.07 & 69.59 & 80.41 \\
        & MTrajRec          & 187.1 & 718.4 & 81.12 & 81.73 & 83.75 & 114.9 & 332.3 & 71.65 & 70.92 & 80.35 \\
        & T3S + Decoder     & 187.1 & 713.0 & 80.90 & 82.78 & 83.15 & 110.1 & 328.0 & 71.78 & 71.61 & 80.16 \\
        & TERI + Decoder    & 186.9 & 710.4 & 81.25 & 81.89 & 83.92 & 113.2 & 325.9 & 71.53 & 71.38 & 80.29 \\
        & TrajBERT + Decoder& 183.2 & 710.7 & 81.38 & 81.72 & 83.65 & 112.7 & 329.5 & 71.63 & 71.47 & 80.39 \\
        & RNTrajRec         & 177.9 & 702.5 & 81.88 & 82.09 & 84.84 & 110.3 & 325.7 & 72.31 & 71.88 & 80.57 \\
        & MM-STGED          & 154.0 & 633.5 & 84.26 & 84.15 & 85.92 & 108.2 & 321.9 & 73.16 & 72.27 & 80.81 \\
        & PLMTrajRec        & \second{141.4} & \second{290.8} & \second{87.17} & \second{87.99} & \second{90.52} & \second{95.6} & \first{211.7} & \second{74.42} & \second{72.78} & \first{82.82} \\
        & TedTrajRec        & \first{140.0} & \first{290.0} & \first{87.47} & \first{88.19} & \first{90.72} & \first{94.6} & \second{214.2} & \first{74.72} & \first{72.98} & \second{82.42} \\
\cmidrule(lr){2-12}
\multirow{-13}{*}{1 min} & \archname{}& 143.8 & 298.5 & 83.74 & 83.86 & 85.48 & 98.3 & 218.4 & 73.04 & 72.15 & 80.74 \\
\bottomrule
\end{tabular}
}

  \caption{Trajectory recovery accuracy on the Chengdu and Porto datasets under the dense-data training setting. \first{Bold} and \second{underline} indicate the best and second best results, respectively.}
  \label{tab:traj-rec-ref}
\end{table*}

The accuracy reported in Table~\ref{tab:traj-rec} is obtained under our sparse-only training setting, where the learning-based comparison methods are trained on pairs $2\Delta t_a \to \Delta t_a$ constructed from the available sparse trajectories alone, and \archname{} is trained directly on trajectories at $\Delta t_a$ via its cross-rate self-distillation objective.

For reference, Table~\ref{tab:traj-rec-ref} reports the same set of methods under the dense-data training setting, in which dense trajectories at $\Delta t_d$ are additionally available so that each learning-based method can be trained directly on $\Delta t_a \to \Delta t_d$ pairs that match the test target.
Comparing the two settings, the learning-based comparison methods degrade substantially when restricted to sparse-only training, reflecting the gap between the target sampling interval seen at training time ($\Delta t_a$) and the one required at test time ($\Delta t_d < \Delta t_a$).
\archname{} shows a smaller degradation in accuracy across the two settings.
This indicates that \archname{} generalizes across the gap between $\Delta t_a$ and $\Delta t_d$, and motivates its design that requires neither dense trajectories nor source--target pairs for training.

Under the dense-data training setting, \archname{} achieves coordinate recovery accuracy (MAE and RMSE) comparable to PLMTrajRec, a state-of-the-art comparison method.
However, its road network metrics (Acc, Recall, Prec) are worse than those of PLMTrajRec.
This is expected, as \archname{} obtains road segment indices by applying map-matching as a post-processing step on the recovered coordinates, while some comparison methods are trained end-to-end on road segments using map-matched dense trajectories as targets.
This end-to-end supervision benefits road network prediction when such dense ground truth is available.

\section{Experimental Setup}

\subsection{Coordinate Preprocessing}
\label{sec:app-coord}
Before being input to the model, raw GPS coordinates (longitude, latitude) in the WGS\,84 geodetic system are projected to a local Cartesian frame using the Universal Transverse Mercator (UTM) projection via the \texttt{pyproj} library, with the UTM zone selected based on each dataset's geographic location.
Let $(\tilde{x}_i, \tilde{y}_i)$ denote the resulting UTM easting and northing of point $i$ in meters.
The coordinates are then centered and scaled:
\begin{equation}
\label{eq:coord-preprocess}
  x_i = \frac{\tilde{x}_i - \bar{\tilde{x}}}{1000} \quad y_i = \frac{\tilde{y}_i - \bar{\tilde{y}}}{1000},
\end{equation}
where $\bar{\tilde{x}}$ and $\bar{\tilde{y}}$ are the dataset-wide means of the UTM easting and northing values.
The resulting coordinates $c_i = (x_i, y_i)$ are in kilometers, centered at the dataset centroid.

\subsection{Trajectory Downsampling}
\label{sec:app-downsampling}
Given a trajectory $\gT = \langle (c_1, t_1), \ldots, (c_n, t_n) \rangle$ at base sampling interval $\Delta t_b$ (15 seconds in our experiments), we downsample it to a target available sampling interval $\Delta t_a$ by selecting points at indices $\{i_1, i_2, \ldots, i_M\}$, where $s = \Delta t_a / \Delta t_b$ and $M = \lfloor (n-1)/s \rfloor + 1$:
\begin{equation}
i_j = \begin{cases}
1 + (j-1)\,s & j = 1, \ldots, M-1 \\
n & j = M
\end{cases}
\end{equation}
That is, we select every $s$-th point starting from the first, but replace the last selected index with the trajectory's final index $n$.
This replacement, rather than appending $n$ as an additional point, ensures that the interval between any two consecutive selected points is at least $\Delta t_a$.

\subsection{Experimental Environment}
\label{apx:environment}

\paragraph{Hardware.}
All experiments are conducted on an internal GPU cluster managed by the SLURM workload scheduler.\footnote{\url{https://slurm.schedmd.com/overview.html}}
Each compute node is equipped with two AMD EPYC 7302 16-core processors (32 cores, 64 threads total, base 1.5\,GHz, boost 3.0\,GHz), 256\,GB of system memory, and three NVIDIA A40 GPUs (48\,GB memory each).
Each experiment uses a single A40 GPU, 4 CPU cores, and 64\,GB of system memory.

\paragraph{Software.}
The implementation uses Python~3.12 and PyTorch~2.9.1~\citep{paszke2019pytorch} with CUDA~12.4.
Key dependencies include NumPy~2.4.1~\citep{harris2020array} and pandas~2.3.3~\citep{mckinney2010data}.
All experiments run inside Singularity~\citep{kurtzer2017singularity} containers built from the \texttt{nvidia/cuda:12.4.1-devel-ubuntu22.04} base image to ensure reproducibility across nodes.

\subsection{Evaluation Metrics}
\label{sec:app-metrics}
Following existing works~\citep{ren2021mtrajrec, chen2023rntrajrec, wei2024micro, wei2025plmtrajrec}, we use five metrics to evaluate the accuracy of recovered dense trajectories.

For coordinates, let $c_i$ and $\hat{c}_i$ denote the ground-truth and recovered coordinates of the $i$-th recovered trajectory point. We use:
\begin{equation}
\begin{split}
\mathrm{MAE} &= \frac{1}{m}\sum_{i=1}^{m} \mathrm{dist}(c_i, \hat{c}_i) \\
\mathrm{RMSE} &= \sqrt{\frac{1}{m}\sum_{i=1}^{m} \mathrm{dist}(c_i, \hat{c}_i)^2},
\end{split}
\end{equation}
where $\mathrm{dist}(c_i, \hat{c}_i)$ is the shortest distance along the road network between $c_i$ and $\hat{c}_i$, in meters~\citep{ren2021mtrajrec}. Lower values indicate higher accuracy.

For road segments, let $e_i$ and $\hat{e}_i$ denote the ground-truth and recovered road segments of the $i$-th recovered trajectory point, and let $\gE = \{e_1, \ldots, e_m\}$ and $\hat{\gE} = \{\hat{e}_1, \ldots, \hat{e}_m\}$ denote the set of distinct road segments in each trajectory. We use:
\begin{equation}
\begin{split}
\mathrm{Acc} &= \frac{1}{m}\sum_{i=1}^{m} \1\{e_i = \hat{e}_i\} \\
\mathrm{Recall} &= \frac{|\gE \cap \hat{\gE}|}{|\gE|} \\
\mathrm{Prec} &= \frac{|\gE \cap \hat{\gE}|}{|\hat{\gE}|},
\end{split}
\end{equation}
where $\1\{\cdot\}$ is the indicator function. Higher values indicate more accurate road segment recovery.

\end{document}